\documentclass[final]{dynafront2026}

\usepackage{mathtools}
\usepackage{booktabs}
\usepackage{iftex}
\ifXeTeX
  \usepackage{fontspec}
\else
  
\fi
\hypersetup{hidelinks,pdfauthor={Christian L. Hines},
  pdftitle={Gauge Freedom as a Numerical Design Variable in Generative Dynamics}}

\newcommand{\R}{\mathbb{R}}
\newcommand{\E}{\mathbb{E}}
\newcommand{\N}{\mathcal{N}}
\newcommand{\tr}{\operatorname{tr}}
\newcommand{\range}{\operatorname{range}}
\newcommand{\diag}{\operatorname{diag}}

\newcommand{\Wtwo}{W_2^2}

\title[Gauge Freedom as a Numerical Design Variable]{Gauge Freedom as a Numerical Design Variable\\in Generative Dynamics}
\optauthor{%
\Name{Christian L. Hines} \Email{chines@turing.ac.uk}\\
\addr The Alan Turing Institute, United Kingdom}

\begin{document}

\maketitle

\begin{abstract}
Many generative models produce samples by numerically transporting noise towards a target distribution. Two velocity fields can produce the same distribution at every instant yet give very different results after a few numerical steps. Can we exploit this freedom to improve sampling accuracy? For a contracting Gaussian in the plane, we find a rotation that raises the convergence order of the Runge--Kutta covariance approximation by one. A small correction that depends on the step size can make the covariance exact at every grid point. In a separate Gaussian flow-matching example, a perturbation along density contours chosen to minimise endpoint error reduces the squared Wasserstein distance by nearly five orders of magnitude after eight Euler steps, even though it increases the population regression loss. Both calculations use known densities and isolate how the choice of velocity field affects sampling accuracy.
\par Code and results are available at \href{https://github.com/crimbs/gauge-design}{\texttt{github.com/crimbs/gauge-design}}.
\end{abstract}

\section{Introduction}
In flow matching, a model learns a velocity field that gradually transforms a simple distribution into the distribution of the data \citep{lipman2023flow}. To generate a sample, we draw a starting point from the simple distribution and follow the field numerically. When we can afford only a few steps, the choice of field can have a large effect on accuracy.

As an example, consider a contracting isotropic Gaussian. Rotating the points as they contract leaves the evolving density unchanged. Yet in a single Euler step, the tangential velocity adds a positive term to the squared radius which can compensate for excessive contraction.

Given a sequence of distributions and a numerical solver, which velocity field should we integrate? A velocity field $v_t$ transporting a density $\rho_t$ satisfies the continuity equation
\begin{equation}
  \partial_t\rho_t=-\nabla\!\cdot(\rho_t v_t).
  \label{eq:continuity}
\end{equation}
Adding any perturbation $k_t$ satisfying $\nabla\!\cdot(\rho_t k_t)=0$ leaves this equation unchanged. We call such a perturbation a \emph{gauge}. It can change individual trajectories while preserving the marginal distribution at every time.

We derive a criterion for cancelling the leading numerical error and a closed-form rotation rate for Gaussian contraction. A second Gaussian example shows how minimising the flow-matching loss can worsen sampling accuracy. Appendix~\ref{app:finite} examines how a gauge affects the accumulation of errors in a finite-state system.

\paragraph{Related work.}
A density path can admit many velocity fields \citep{horvat2024gauge} or, more generally, Markov generators \citep{holderrieth2025generator}. Flux matching exploits a related freedom for stationary laws \citep{paohuang2026flux}. Backward error analysis studies the modified equation followed by a numerical method \citep{hairer2006geometric,bronasco2026hopf}. \citet{obzherin2026density} use the resulting density error to select a velocity field, whilst in a companion paper they characterise which laws a fixed solver can reach by varying the field along a prescribed path \citep{obzherin2026finite}.

Other choices include the time grid \citep{karras2022edm}, solver \citep{lu2022dpmsolver,shaul2024bespoke} and interpolation speed \citep{bondar2026velocity}. One can also adapt the velocity after training \citep{praneeth2026velocity} or regularise strain and vorticity \citep{tao2026strain}. Here we fix the solver and path to compare the field preferred by regression with the one preferred by the sampler.

\section{Training loss and numerical error}
Let $\mathcal G\subset\R^r$ parameterise a family of velocity fields $v_t^g$ that transport the same density path $(\rho_t)$. Fix a terminal statistic $Y^\star\in\R^m$ of the exact distribution and let $Y_h(g)$ denote its numerical approximation with step size $h$. Although the exact statistic is independent of $g$, its numerical approximation need not be.

The training loss can distinguish fields that transport the same density. Let $V_t$ be a square-integrable conditional flow-matching target and $u_t(x)=\E[V_t\mid X_t=x]$. For any square-integrable perturbation $k_t(X_t)$, orthogonality of conditional expectation gives
\begin{equation}
\E\|u_t(X_t)+k_t(X_t)-V_t\|^2
=\E\|u_t(X_t)-V_t\|^2+\E\|k_t(X_t)\|^2.
\label{eq:regression}
\end{equation}
The regression loss therefore penalises even a perturbation that preserves every marginal. To see how the solver can favour such a perturbation, consider the leading term in the error of $Y_h$.
\begin{theorem}[Leading error for a fixed probability path]\label{thm:projection}
Suppose $\mathcal G$ is compact, $C:\mathcal G\to\R^m$ is continuous, and, uniformly for $g\in\mathcal G$,
\[
Y_h(g)=Y^\star+h^p C(g)+o(h^p).
\]
Let $d$ be a non-negative discrepancy that is twice continuously differentiable near $Y^\star$, with $d(Y^\star)=0$, $\nabla d(Y^\star)=0$, and Hessian $M\succ0$. Then
\[
h^{-2p}d\{Y_h(g)\}\longrightarrow \tfrac12 C(g)^\top M C(g)
\]
uniformly on $\mathcal G$. Hence every accumulation point of finite-$h$ minimisers minimises the leading coefficient $\|C(g)\|_M^2$. For the unconstrained affine family $C(g)=C_0+Ag$, $g\in\R^r$, the minimum-Euclidean-norm optimiser is
\[
g_0=-(A^\top M A)^\dagger A^\top M C_0,
\]
and the leading error can be cancelled if and only if $C_0\in\range(A)$. For a constrained set $\mathcal G$, this formula applies when $g_0\in\mathcal G$, and cancellation requires $-C_0\in A\mathcal G$.
\end{theorem}

This follows by Taylor expansion and weighted least squares (Appendix~\ref{app:proofs}). The criterion identifies when the leading term can vanish. It gives no rate for the remaining error beyond the assumed remainder. In the following example we can calculate the next order directly.

\section{A closed-form Runge--Kutta gauge}
Let $\lambda>0$ be the contraction rate. On $[0,T]$, take $N$ uniform steps of size $h=T/N$ for the flow
\begin{equation}
\begin{gathered}
\dot X_t=(-\lambda I+\omega J)X_t,\qquad X_0\sim\N(0,I_2),\\
J=\begin{pmatrix}0&1\\-1&0\end{pmatrix}.
\end{gathered}
\label{eq:linear}
\end{equation}
Since $e^{\omega tJ}$ is orthogonal,
$X_t\sim\N(0,e^{-2\lambda t}I_2)$ for every $\omega$. Rotation is therefore an exact gauge of the entire marginal path.

Let a Runge--Kutta method have real stability function $R$ and stability order $p$, meaning that its leading scalar defect is
\begin{equation}
R(z)=e^z+\kappa z^{p+1}+O(z^{p+2}),\qquad \kappa\neq0.
\label{eq:stability}
\end{equation}
One step of \eqref{eq:linear} multiplies the covariance by
$q_h(\omega)=|R\{h(-\lambda+i\omega)\}|^2$, whereas the exact multiplier is $e^{-2\lambda h}$.

\begin{theorem}[Rotation for Gaussian contraction]\label{thm:rk}
Under \eqref{eq:stability}, set
\[
c_p=\tan\!\left(\frac{\pi}{2(p+1)}\right).
\]
The fixed gauges $\omega=\pm\lambda c_p$ satisfy
\[
q_h(\omega)-e^{-2\lambda h}=O(h^{p+2}).
\]
At any fixed terminal time, the marginal covariance error is therefore $O(h^{p+1})$, one order above the ungauged method. Moreover, for sufficiently small $h$ there is a smooth branch
$\omega_h=\lambda c_p+O(h)$ such that $q_h(\omega_h)=e^{-2\lambda h}$ exactly.
\end{theorem}

To see the cancellation, write $z=\lambda h(-1+ic)$. The leading covariance defect is proportional to
$\operatorname{Re}(-1+ic)^{p+1}$. With $c=\tan\alpha$, this term is proportional to $\cos\{(p+1)\alpha\}$ and vanishes at $\alpha=\pi/[2(p+1)]$. The derivative with respect to $c$ is non-zero there, giving the exact branch by the implicit function theorem.

\begin{figure}[t]
\centering
\subfigure{\includegraphics[width=0.48\linewidth]{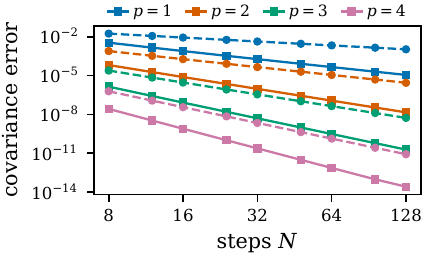}\label{fig:rk}}\hfill
\subfigure{\includegraphics[width=0.48\linewidth]{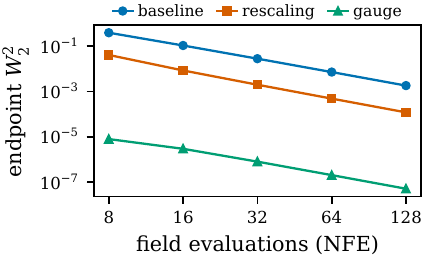}\label{fig:fm}}
\caption{\textup{(a)} Covariance error with and without rotation. Colour indicates stability order $p$. Dashed lines show $\omega=0$ and solid lines show $|\omega|=\lambda c_p$. \textup{(b)} Endpoint error for Euler on the flow-matching path. We tune the rotation and the rescaling separately at each evaluation budget. Only the rotation preserves the path.}
\label{fig:main}
\end{figure}

\citet[Corollary~26]{obzherin2026finite} derive a family of exact rotation rates indexed by $j$. The $j=0$ branch coincides with $\omega_h$ above. Holding the limiting frequency fixed instead gives the order improvement in Figure~\ref{fig:main}\textup{(a)} for the first four Taylor stability polynomials ($\lambda=T=1$). For Euler, setting $|\omega|=\lambda$ makes $(1-\lambda h)^2+\omega^2h^2$ match $e^{-2\lambda h}$ through the quadratic term.

\section{An eight-step flow-matching calculation}
How large can the discrepancy between training and sampling be at a fixed step count? We use the linear interpolation of independent Gaussian samples \citep{lipman2023flow}. Let $X_0\sim\N(0,I_2)$ and $X_1\sim\N(0,\Sigma_1)$, with

\[
\Sigma_1=\diag(9,0.1),\qquad X_t=(1-t)X_0+tX_1.
\]
The conditional velocity target is $V=X_1-X_0$. Writing its state covariance and cross-covariance as
\[
S_t=\operatorname{Cov}(X_t)=(1-t)^2I+t^2\Sigma_1,
\qquad C_t=\operatorname{Cov}(V,X_t)=t\Sigma_1-(1-t)I,
\]
Gaussian conditioning yields the linear population field
$u_t(x)=\E[V\mid X_t=x]=A_tx$ with $A_t=C_tS_t^{-1}$.
Because $\rho_t$ is the density of $\N(0,S_t)$, its score is $-S_t^{-1}x$, and the family
\begin{equation}
k_t^\omega(x)=\omega J\nabla\log\rho_t(x)=-\omega J S_t^{-1}x
\label{eq:gauge}
\end{equation}
is a gauge because $J$ is skew-symmetric and the Hessian of $\rho_t$ is symmetric. Hence
$\nabla\!\cdot(\rho_t k_t^\omega)=\omega\,\tr(J\nabla^2\rho_t)=0$.
Writing $\mathcal R_t(f)=\E\|f(X_t)-V\|^2$, \eqref{eq:regression} gives
\[
\mathcal R_t(u_t+k_t^\omega)-\mathcal R_t(u_t)
=\omega^2\tr(S_t^{-1})>0
\quad (\omega\neq0).
\]
Thus every non-zero rotation increases the loss at every time.

We propagate the covariance through each Euler or Heun step and compute the squared Wasserstein distance $\Wtwo$ to the target Gaussian \citep{givens1984wasserstein}. For comparison, we also rescale the velocity to $(1+a(1-t))u_t$, which changes the continuous path for $a\ne0$. For each solver and each budget of field evaluations, we tune $\omega$ and $a$ separately to minimise the endpoint distance using the known target covariance.

After eight Euler steps, $\Wtwo$ falls from $0.38$ for the regression optimum to $0.040$ with rescaling and to $7.9\times10^{-6}$ with rotation. Figure~\ref{fig:main}\textup{(b)} shows the same ranking at finer step sizes. With Heun, rescaling gives the smaller error at every tested budget (Appendix~\ref{app:heun}).

The eight-step result comes from the exact covariance recursion for this anisotropic path. Theorem~\ref{thm:rk} concerns an isotropic contraction as $h\to0$ and does not predict the size of this reduction. We have measured the error at the tuned value of $\omega$ and have not assessed sensitivity to mistuning.

\newpage
\section{Discussion}
For isotropic contraction the stability function determines a rotation rate before we take a single step. For the anisotropic flow we tune the rotation directly against the known endpoint error. \citet{pierret2025diffusion} compute exact Wasserstein errors for Gaussian diffusion models. In Gaussian flow matching, \citet{claustre2026gaussian} vary the regression target variance while keeping the probability flow fixed. Here the regression target stays fixed and we vary the velocity field along the same density path.

\paragraph{Preserving the path.}
For a smooth density and a constant skew-symmetric matrix $J$, the identity $\nabla\!\cdot(J\nabla\rho_t)=0$ holds in any dimension. If we replace the score by an estimate $s_t$, the additional divergence is
\[
\omega\,\nabla\!\cdot\bigl[\rho_t J(s_t-\nabla\log\rho_t)\bigr].
\]
Even a small score error can have a large spatial derivative. A practical test would be to freeze a learned velocity field and compare the original and perturbed distributions at several times under high-accuracy integration. This would help distinguish changes to the continuous path from improvements in the numerical approximation.

\paragraph{Computational cost.}
Here the score is known analytically. In practice, a separate score model could be trained on the same interpolated samples used for flow matching. This would add the cost of training the model and evaluating it at each solver stage. The evaluation counts in Figure~\ref{fig:main} also exclude the search over $\omega$. A fair comparison would allow the original sampler to spend the same computational budget on a finer time grid.

In experiments with pretrained models, \citet{obzherin2026finite} find that the effect of a correction on sample quality depends on when it is applied. Our Gaussian calculation shows that, even with an exact score, reducing the population regression loss can increase the sampler's endpoint error.

\bibliography{references}

\clearpage
\appendix
\section{Proofs}\label{app:proofs}

\subsection{Proof of Theorem~\ref{thm:projection}}
Write $e_h(g)=Y_h(g)-Y^\star=h^pC(g)+o(h^p)$ uniformly on the compact set $\mathcal G$. A second-order Taylor expansion gives
\[
d(Y^\star+e)=\tfrac12 e^\top M e+o(\|e\|^2).
\]
Uniformity of the expansion for $Y_h$ implies
\[
h^{-2p}d\{Y_h(g)\}=\tfrac12 C(g)^\top M C(g)+o(1)
\]
uniformly on $\mathcal G$. Uniform convergence on a compact set gives the claim about accumulation points of minimisers.

For an affine coefficient $C(g)=C_0+Ag$, minimising $\|C_0+Ag\|_M^2$ yields the normal equations
$A^\top M A g=-A^\top MC_0$. Over $\R^r$, the stated minimum-norm solution follows from the Moore--Penrose pseudoinverse. The residual can vanish exactly if and only if $C_0\in\range(A)$. Restricting $g$ to $\mathcal G$ adds the stated feasibility conditions.

\subsection{Proof of Theorem~\ref{thm:rk}}
Let $c=\omega/\lambda$ and $z=\lambda h(-1+ic)$. Since $\kappa$ in \eqref{eq:stability} is real,
\begin{align*}
|R(z)|^2-e^{z+\bar z}
&=\bigl(e^z+\kappa z^{p+1}+O(z^{p+2})\bigr)
  \bigl(e^{\bar z}+\kappa \bar z^{p+1}+O(|z|^{p+2})\bigr)
  -e^{z+\bar z}\\
&=2\kappa(\lambda h)^{p+1}\operatorname{Re}(-1+ic)^{p+1}+O(h^{p+2}).
\end{align*}
Write $c=\tan\alpha$. Then $-1+ic$ has argument $\pi-\alpha$, and
\[
\operatorname{Re}(-1+ic)^{p+1}
=(1+c^2)^{(p+1)/2}\cos\{(p+1)(\pi-\alpha)\}.
\]
Up to an irrelevant sign, the leading coefficient is proportional to $\cos\{(p+1)\alpha\}$, which vanishes at $\alpha=\pi/[2(p+1)]$. Hence $c=c_p$ cancels the $h^{p+1}$ covariance defect, leaving $O(h^{p+2})$. The same holds for $-c_p$ because the covariance multiplier is even in $\omega$.

At fixed terminal time $T$, write $q_h=e^{-2\lambda h}+O(h^{p+2})$. Then
$q_h^{T/h}=e^{-2\lambda T}+O(h^{p+1})$, proving the global marginal order. Finally, divide
$|R\{\lambda h(-1+ic)\}|^2-e^{-2\lambda h}$ by $h^{p+1}$. The resulting function extends smoothly to $h=0$, vanishes at $(0,c_p)$, and has non-zero derivative with respect to $c$ there. The implicit function theorem therefore gives a smooth branch $c_h=c_p+O(h)$ solving the exact one-step covariance equation and repeating that step makes every grid-point covariance exact.

\section{Finite-state singular gauge}\label{app:finite}
Let $\pi_t$ be a row probability satisfying $\dot\pi_t=\pi_tQ$, and define
\begin{equation}
K_t=\mathbf1\pi_t-I.
\label{eq:Kt}
\end{equation}
Since $\pi_tK_t=0$ and $K_t\mathbf1=0$, adding $\gamma K_t$ preserves the forward equation along the exact path. Moreover, for any row probability $q$, $qK_t=\pi_t-q$. Thus
\[
q_{k+1}=q_k(I+hQ)+h\gamma(\pi_{t_k}-q_k).
\]
With $e_k=q_k-\pi_{t_k}$ and ordinary Euler local truncation error $\tau_k=O(h^2)$,
\[
e_{k+1}=e_k\{I+hQ-h\gamma I\}-\tau_k.
\]
For fixed $\gamma$, the propagator is $I+O(h)$, so $O(h^2)$ local errors accumulate over $O(1/h)$ steps and the method remains first order. If $h\gamma=\beta\in(0,1]$ is fixed, the propagator is $(1-\beta)I+hQ$. Under the usual bounded-propagator conditions, its norm is at most $1-c\beta$ for sufficiently small $h$ in a suitable finite-dimensional norm. Unrolling the recursion gives a geometrically weighted sum of $O(h^2)$ terms and therefore terminal error $O(h^2/\beta)$.

\begin{figure}[ht]
\centering
\includegraphics[width=0.56\linewidth]{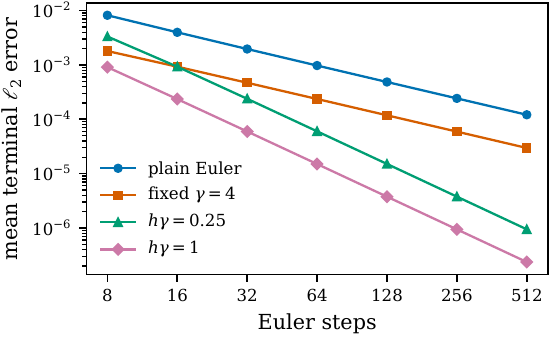}
\caption{Mean terminal error over 20 eight-state systems. With fixed $\gamma$, Euler retains first-order convergence. With fixed $h\gamma$, earlier local errors decay geometrically.}
\label{fig:finite}
\end{figure}

Even when $Q+\gamma K_t$ is a valid generator, the Euler update can have negative diagonal entries. We tested 20 random eight-state rate matrices up to time one. Across $8$ to $512$ steps, the mean fitted orders are $1.01$ for plain Euler, $0.99$ for fixed $\gamma=4$, $1.97$ for $h\gamma=0.25$, and $1.99$ for $h\gamma=1$. Figure~\ref{fig:finite} shows the mean terminal errors.

\section{Additional Runge--Kutta diagnostic}
\begin{figure}[ht]
\centering
\includegraphics[width=0.56\linewidth]{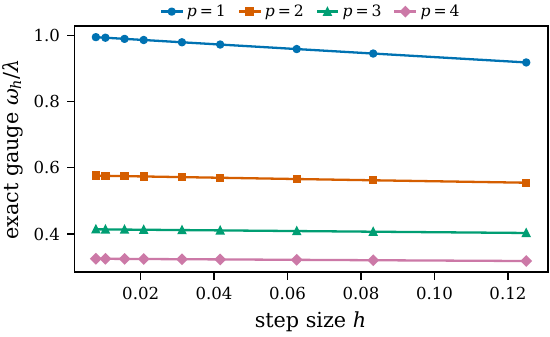}
\caption{The exact one-step gauge $\omega_h/\lambda$ converges to $c_p=\tan(\pi/[2(p+1)])$ for the first four Taylor stability polynomials.}
\label{fig:branch}
\end{figure}

The step-dependent rotation in Theorem~\ref{thm:rk} converges to the closed-form fixed gauge as $h\to0$. Figure~\ref{fig:branch} shows the solution of the scalar equation
$|R\{h(-\lambda+i\omega)\}|^2=e^{-2\lambda h}$ near $\lambda c_p$.

\section{Additional Heun result}\label{app:heun}
\begin{figure}[ht]
\centering
\includegraphics[width=0.56\linewidth]{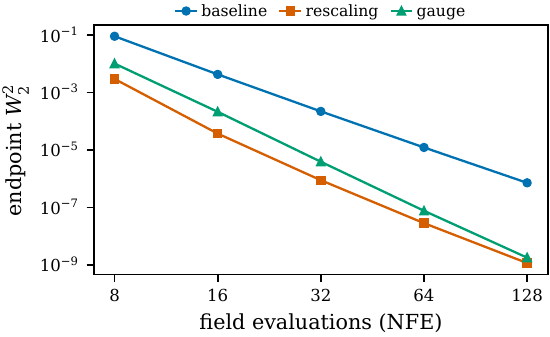}
\caption{The same Gaussian flow-matching experiment with Heun, counting two field evaluations per step.}
\label{fig:heun}
\end{figure}

Both modifications improve on the original field for Heun. Rescaling gives the lower error at all five budgets (Figure~\ref{fig:heun}), reversing the ranking for Euler.

\section{Experimental details}
For a linear field $M_t x$, each step updates the covariance by $S\mapsto PSP^\top$. Euler uses $P=I+hM_t$. Heun uses
\[
P=I+\frac h2\bigl(M_t+M_{t+h}+hM_{t+h}M_t\bigr).
\]
The terminal metric is the closed-form Gaussian squared Wasserstein distance
\[
W_2^2\{\N(0,C),\N(0,T)\}
=\tr C+\tr T-2\tr\bigl[(T^{1/2}CT^{1/2})^{1/2}\bigr].
\]
At each budget we use bounded scalar minimisation over $a\in[-2,5]$ and $\omega\in[-5,5]$ for rescaling and rotation, respectively.

For eight Euler steps, the unmodified field gives $\Wtwo=0.3835$. The fitted rescaling gives $\Wtwo=0.04013$ at $a\approx0.818$, and the rotation gives $\Wtwo=7.90\times10^{-6}$ at $|\omega|\approx1.591$. These errors use the unrounded parameters.
\end{document}